\documentclass[sigconf,pbalance]{acmart}
\usepackage{multirow}
\usepackage{placeins}
\usepackage{algorithm}
\usepackage{algpseudocode}

\graphicspath{{Figures/}}

\AtBeginDocument{%
  }

\copyrightyear{2027}
\acmYear{2027}
\setcopyright{cc}
\setcctype{by}
\acmConference[WSDM 2027] {Proceedings of the Twentieth ACM International Conference on Web Search and Data Mining}{February 15--19, 2027}{Hong Kong, Hong Kong.}
\acmBooktitle{Proceedings of the Twentieth ACM International Conference on Web Search and Data Mining (WSDM 2027), February 15--19, 2027, Hong Kong, Hong Kong}
\acmISBN{979-8-4007-3117-4/2027/02}
\acmDOI{10.1145/3862322.3863625}

\begin{document}

\title{One Forecast, One World: Adaptive Evidence Reasoning for Context-Aware Time Series Forecasting}

\author{Mingyue Cheng}
\affiliation[obeypunctuation=true]{%
  \department{State Key Laboratory of Cognitive Intelligence},
  \institution{University of Science and Technology of China}\\
  \city{Hefei}, \state{Anhui Province}, \country{China}}
\email{mycheng@ustc.edu.cn}

\author{Xiaoyu Tao}
\affiliation[obeypunctuation=true]{%
  \department{State Key Laboratory of Cognitive Intelligence},
  \institution{University of Science and Technology of China}\\
  \city{Hefei}, \state{Anhui Province}, \country{China}}
\email{txytiny@mail.ustc.edu.cn}

\author{Ze Guo}
\affiliation[obeypunctuation=true]{%
  \department{State Key Laboratory of Cognitive Intelligence},
  \institution{University of Science and Technology of China}\\
  \city{Hefei}, \state{Anhui Province}, \country{China}}
\email{gz1504921411@mail.ustc.edu.cn}

\author{Qi Liu}
\authornote{Corresponding author.}
\affiliation[obeypunctuation=true]{%
  \department{State Key Laboratory of Cognitive Intelligence},
  \institution{University of Science and Technology of China}\\
  \city{Hefei}, \state{Anhui Province}, \country{China}}
\email{qiliuql@ustc.edu.cn}

\author{Bokai Pan}
\affiliation[obeypunctuation=true]{%
  \department{State Key Laboratory of Cognitive Intelligence},
  \institution{University of Science and Technology of China}\\
  \city{Hefei}, \state{Anhui Province}, \country{China}}
\email{bk2585934928@mail.ustc.edu.cn}

\author{Shangtong Ye}
\affiliation[obeypunctuation=true]{%
  \department{State Key Laboratory of Cognitive Intelligence},
  \institution{University of Science and Technology of China}\\
  \city{Hefei}, \state{Anhui Province}, \country{China}}
\email{yst18349635@mail.ustc.edu.cn}

\author{Shijin Wang}
\affiliation[obeypunctuation=true]{%
  \department{State Key Laboratory of Cognitive Intelligence},
  \institution{iFLYTEK Research}\\
  \city{Hefei}, \state{Anhui Province}, \country{China}}
\email{sjwang3@iflytek.com}

\author{Enhong Chen}
\affiliation[obeypunctuation=true]{%
  \department{State Key Laboratory of Cognitive Intelligence},
  \institution{University of Science and Technology of China}\\
  \city{Hefei}, \state{Anhui Province}, \country{China}}
\email{cheneh@ustc.edu.cn}

\renewcommand{\shortauthors}{Cheng et al.}

\begin{abstract}

Time series forecasting (TSF) is fundamental to decision-making across a wide range of real-world systems. Recent large language model (LLM)-driven TSF methods increasingly augment historical signals with richer contextual information, implicitly assuming that more information improves forecasting performance. However, our empirical investigation challenges this assumption, revealing substantial instance-level predictive heterogeneity: even within the same domain, evidence needs vary across forecasting instances. Uniform information enrichment may instead introduce redundancy, interference, and error propagation. Motivated by this observation, we reformulate LLM-driven TSF as an adaptive evidence reasoning process and propose AdaCast, a state-evolving agentic forecasting framework. AdaCast constructs a hierarchical candidate evidence space covering temporal features, evolution rules, and reasoning experiences, and maintains an explicit forecasting state through an adaptive reasoning loop that diagnoses evidence gaps and determines which evidence to retrieve, filter, integrate, and verify, as well as when to stop. By preparing broadly but reasoning selectively, AdaCast adapts evidence composition and reasoning to each forecasting instance. Extensive experiments demonstrate strong performance against competitive baselines, while further analyses validate adaptive evidence selection and stopping and reveal interpretable evidence utilization patterns. These results suggest that effective context-aware forecasting requires the right evidence for each forecasting instance, rather than simply more evidence. Our code is available at \url{https://github.com/Xiaoyu-Tao/AdaCast}.

\end{abstract}


% Use a comma between the displayed CCS concepts.
\makeatletter
\patchcmd{\ccsdesc@parse}{\else; \fi}{\else, \fi}{}{%
  \PackageError{paper}{Could not update the CCS list separator}{}}
\makeatother


\maketitle

\section{Introduction}

\begin{figure}[t]
    \centering
    \includegraphics[width=\linewidth]{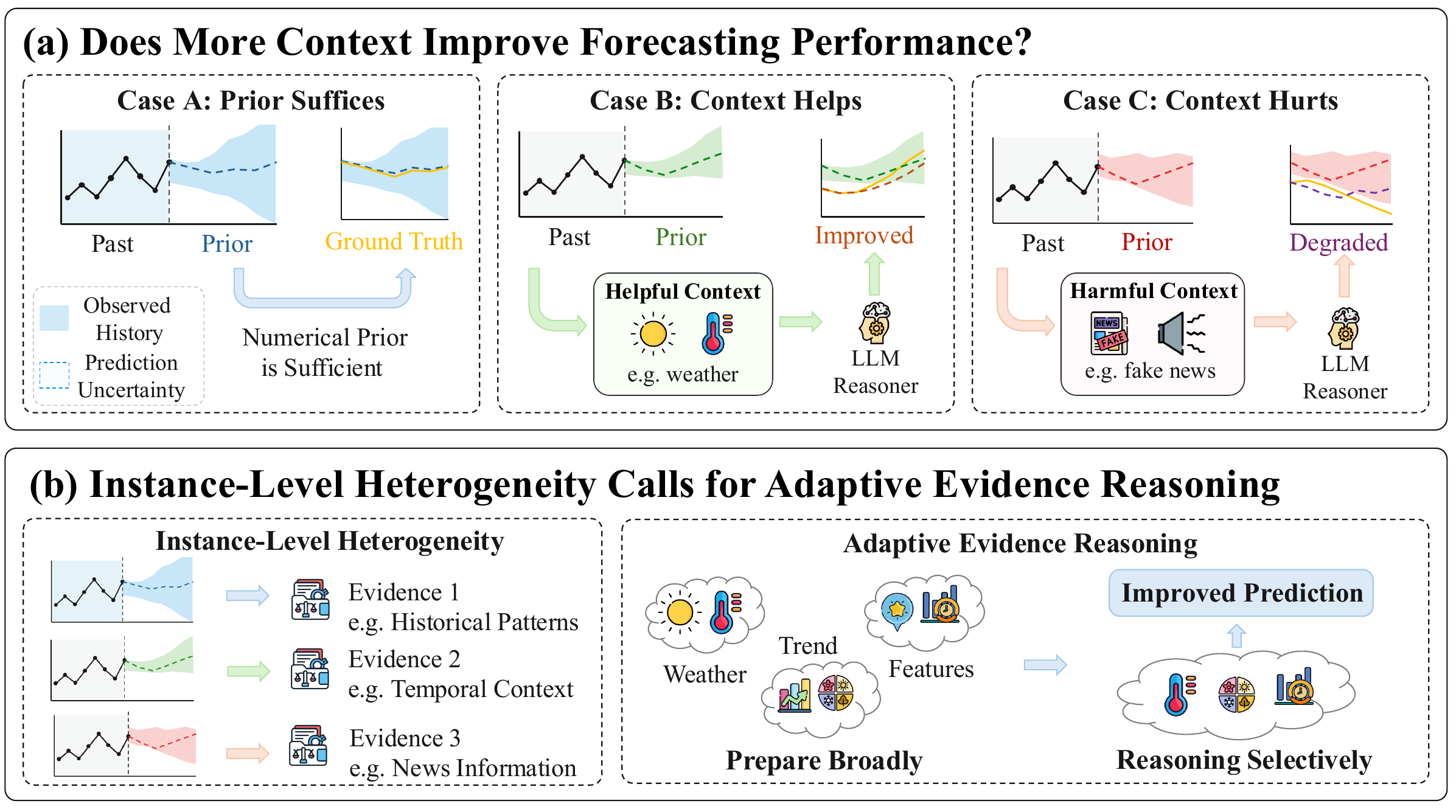}
    \caption{Instance-level predictive heterogeneity in context-aware time series forecasting.}
    \label{fig:motivation}
\end{figure}

Time series forecasting is fundamental to decision-making across a wide range of real-world systems, including energy~\cite{hong2016gefcom2014}, transportatio~\cite{guo2019attention}, and finance~\cite{feng2019temporal}. Yet, forecasting real-world dynamics remains challenging, as future evolution is often jointly shaped by historical patterns, changing system states, and diverse contextual factors~\cite{williams2024context,azad2024vision}.
Accurate forecasting therefore requires modeling both temporal patterns and the conditions shaping them.

Over the past decades, TSF has evolved from statistical models that characterize temporal dependencies with predefined assumptions~\cite{hyndman2008automatic,box2015time} to deep learning approaches that learn complex nonlinear patterns directly from data~\cite{lai2018modeling,zhou2021informer,tashiro2021csdi}, and more recently to time-series foundation models that pursue transferable forecasting capabilities across datasets and domains~\cite{woo2024unified,das2024decoder}. Building upon this progression, LLM-driven TSF further extends forecasting beyond historical observations by incorporating diverse contextual features, such as weather conditions, external events, textual knowledge, and domain-specific cues~\cite{williams2024context,tao2025values,yang2025timerag}, while leveraging reasoning to interpret their impacts on future dynamics~\cite{cheng2025can,luo2025time,zhao2025timeseriesscientist}. While these advances have substantially expanded the information boundary of TSF~\cite{chang2025survey,cheng2026position}, many recent methods implicitly assume that richer information improves forecasting performance. This raises a fundamental question: do different forecasting instances actually require the same predictive information?

To examine this question, we conduct a systematic empirical investigation at the individual forecasting-instance level. Our results reveal a clear departure from the prevailing assumption: more is better. As illustrated by the representative cases in Figure~\ref{fig:motivation}, historical patterns or predictive priors provide sufficient predictive evidence in Case A, making additional contextual information unnecessary, while relevant contextual features improve prediction accuracy in Case B, and irrelevant or low-quality context may even substantially degrade predictive performance in Case C. Further statistical analyses confirm that such differences persist broadly across test instances and varying contextual conditions. We refer to this phenomenon as instance-level predictive heterogeneity, where forecasting instances, even within the same domain, exhibit distinct requirements for predictive evidence. This finding suggests that uniform information enrichment is fundamentally mismatched with the inherently heterogeneous nature of forecasting: each forecasting instance requires its own specific evidence composition.

These findings motivate us to revisit context-aware TSF from an evidence-driven perspective. Rather than restricting predictive information to contextual features alone, we define evidence as a broader set of information that supports predictive decision-making. Specifically, evidence comprises three types: temporal features, evolution rules, and reasoning experiences. Temporal features encompass historical series characteristics and contextual features, while evolution rules map recurring instance patterns to suitable forecasting models. Reasoning experiences are accumulated from previous forecasting processes and connect temporal features and evolution rules to future outcomes~\cite{tao2026memcast,liu2025contextual}. Importantly, the predictive utility of these evidence types varies across forecasting instances. The key challenge thus shifts from indiscriminately enriching predictive information to identifying the evidence required by each instance~\cite{tan2021sparse}. Accordingly, we formulate context-aware TSF as an adaptive evidence reasoning process that broadly constructs candidate evidence and selectively reasons over it according to instance-specific predictive needs, in line with recent advances in adaptive retrieval and reasoning control~\cite{yang2026graph,petcu2026query,parashar2025inference}.

Guided by this perspective, we propose AdaCast, a state-evolving agentic framework for context-aware TSF. AdaCast first constructs a hierarchical candidate evidence space spanning temporal features, evolution rules, and reasoning experiences, covering what has been observed, how the underlying process may evolve, and how similar forecasting situations were reasoned about in the past. Rather than treating all evidence as equally relevant or consuming it at once, AdaCast maintains an explicit forecasting state that summarizes the current predictive understanding, records incorporated evidence, and identifies unresolved evidence gaps. Based on this state, an adaptive reasoning loop iteratively determines which evidence to retrieve, filter, integrate, compare, or verify while continuously revising the current prediction. Instead of following a fixed evidence pipeline, each reasoning action is selected according to the instance's current evidence needs, allowing AdaCast to focus on informative evidence while avoiding redundancy and interference. The process terminates once sufficient evidence has been accumulated to support the prediction. In this way, AdaCast constructs an evidence composition and reasoning trajectory tailored to each forecasting instance.

The main contributions of this work are summarized as follows:
\begin{itemize}
    \item We identify instance-level predictive heterogeneity in context-aware TSF, revealing diverse evidence needs across instances within the same domain.
     \item We introduce adaptive evidence reasoning and propose AdaCast, which dynamically adapts evidence utilization and reasoning trajectories to each forecasting instance.
     \item We conduct extensive experiments and demonstrate strong overall forecasting performance together with the benefits of adaptive evidence selection and stopping.
\end{itemize}

\section{Preliminaries}
\subsection{Problem Definition}

We characterize context-aware time series forecasting along three hierarchical levels of granularity: scenario, domain, and forecasting instance. A scenario denotes a broad application setting, such as energy or transportation, whereas a domain represents a specific data-generating environment within that scenario. At the finest granularity, a forecasting instance corresponds to an individual prediction task defined at a given forecasting origin within a specific domain.
For a domain ${D}$, we denote its $i$-th forecasting instance as
${I}_i=(\mathbf{X}_i,\mathbf{C}_i,{Q}_i)$,
where $\mathbf{X}_i$ is the historical look-back window, $\mathbf{C}_i$
denotes the available contextual features, and ${Q}_i$ denotes the
forecasting task specification, including the target variable, prediction
horizon, and output constraints. The corresponding future target sequence is
denoted by $\mathbf{Y}_i$. Context-aware TSF aims to estimate
$\hat{\mathbf{Y}}_i=F(\mathbf{X}_i,\mathbf{C}_i,{Q}_i)$
while minimizing the discrepancy between $\hat{\mathbf{Y}}_i$ and
$\mathbf{Y}_i$.
Although instances within the same domain share a common data-generating
environment, they may occur under different predictive conditions. We therefore ask a more specific question: do forecasting instances within the same domain require the same predictive information?

\subsection{Empirical Investigation}

To examine whether richer contextual features consistently improve
forecasting, we conduct an empirical investigation at the forecasting-instance
level with TimeXer~\cite{wang2024timexer}, a deep time-series forecaster that
can incorporate exogenous variables, and TimeReasoner~\cite{cheng2025can}, a
slow-thinking forecasting model.
We organize the investigation into three groups:
\begin{itemize}
    \item \textbf{Group A: Look-back-only forecasting.} In this setting, both TimeXer and TimeReasoner predict using only the historical look-back window, without additional context.
    \item \textbf{Group B: Context-aware forecasting.} The same contextual
    features are added to each model to assess contextual effects under
    deep learning and LLM reasoning paradigms.
    \item \textbf{Group C: Instance-level information-composition
    analysis.} For each instance, we select a numerical prior based on historical
    patterns and validation performance, without using test labels. This prior is
    kept fixed across information configurations to assess their predictive utility.
\end{itemize}
Across all groups, we keep the data split, test instances, look-back window, and evaluation protocol fixed. For LLM-based settings, we use the same reasoning backbone and prompt, varying only the supplied information. We compare cumulative context, knowledge, and experience to assess source effects, and matched versus mismatched context to assess information quality. In Group C, all configurations share the same numerical prior and differ only in additional information.

\FloatBarrier
\begin{table}[t]
  \centering
  \caption{Forecasting performance of deep and LLM-based forecasters with and without contextual information.}
  \label{tab:context-reasoning-comparison}

  \resizebox{\linewidth}{!}{%
  \begin{tabular}{@{}l|cc|cc|cc|cc@{}}
    \toprule
    \multirow{2}{*}{Forecaster and Input}
      & \multicolumn{2}{c|}{BE}
      & \multicolumn{2}{c|}{PJM}
      & \multicolumn{2}{c|}{GEF-S}
      & \multicolumn{2}{c}{GEF-W} \\
    \cmidrule(lr){2-3}
    \cmidrule(lr){4-5}
    \cmidrule(lr){6-7}
    \cmidrule(lr){8-9}
      & MSE & MAE & MSE & MAE & MSE & MAE & MSE & MAE \\
    \midrule

    TimeXer
      & 1.708 & 0.694
      & 0.267 & 0.367
      & 0.250 & 0.299
      & 1.356 & 0.924 \\

    TimeReasoner
      & 1.558 & \underline{0.470}
      & 0.278 & 0.381
      & 0.327 & \textbf{0.248}
      & 1.927 & 1.063 \\

    TimeXer+Context
      & \underline{1.437} & 0.502
      & \underline{0.197} & \underline{0.318}
      & \textbf{0.214} & 0.276
      & \underline{1.227} & \underline{0.895} \\

    TimeReasoner+Context
      & \textbf{1.299} & \textbf{0.466}
      & \textbf{0.168} & \textbf{0.302}
      & \underline{0.216} & \underline{0.262}
      & \textbf{1.219} & \textbf{0.894} \\

    \bottomrule
  \end{tabular}
  }
\end{table}

\begin{table}[t]
  \centering
  \caption{Forecasting performance and instance-wise winning rates under cumulative information configurations. Here, Win. Rate is the percentage of test instances where a configuration achieves the lowest instance-level MSE.}
  \label{tab:evidence-composition}
  \resizebox{\linewidth}{!}{%
  \begin{tabular}{@{}l|cccccccc@{}}
    \toprule
    \multirow{2}{*}{Prediction and Input} & \multicolumn{2}{c}{BE} & \multicolumn{2}{c}{PJM}
      & \multicolumn{2}{c}{GEF-S} & \multicolumn{2}{c}{GEF-W} \\
    \cmidrule(lr){2-3}\cmidrule(lr){4-5}\cmidrule(lr){6-7}\cmidrule(lr){8-9}
      & MSE & Win. Rate & MSE & Win. Rate
      & MSE & Win. Rate & MSE & Win. Rate \\
    \midrule
    Look-back-only Forecaster
        & 1.254 & 20.56\% & 0.171 & \underline{27.50\%}
        & \underline{0.169} & 15.00\% & 1.078 & \underline{22.22\%} \\
      + Context
        & \underline{1.217} & 24.17\% & 0.159 & 22.50\%
        & 0.304 & \underline{27.50\%} & \textbf{0.958} & \textbf{36.11\%} \\
      + Context + Know.
        & \textbf{1.210} & \underline{27.22\%} & \textbf{0.147} & \textbf{29.17\%}
        & 0.186 & \underline{27.50\%} & 1.115 & 19.44\% \\
      + Context + Know. + Exper.
        & 1.241 & \textbf{28.05\%} & \underline{0.150} & 20.83\%
        & \textbf{0.162} & \textbf{30.00\%} & \underline{0.978} & \underline{22.22\%} \\
      \bottomrule
  \end{tabular}
  }
\end{table}

\begin{figure}[t]
    \centering
    \includegraphics[width=\linewidth]{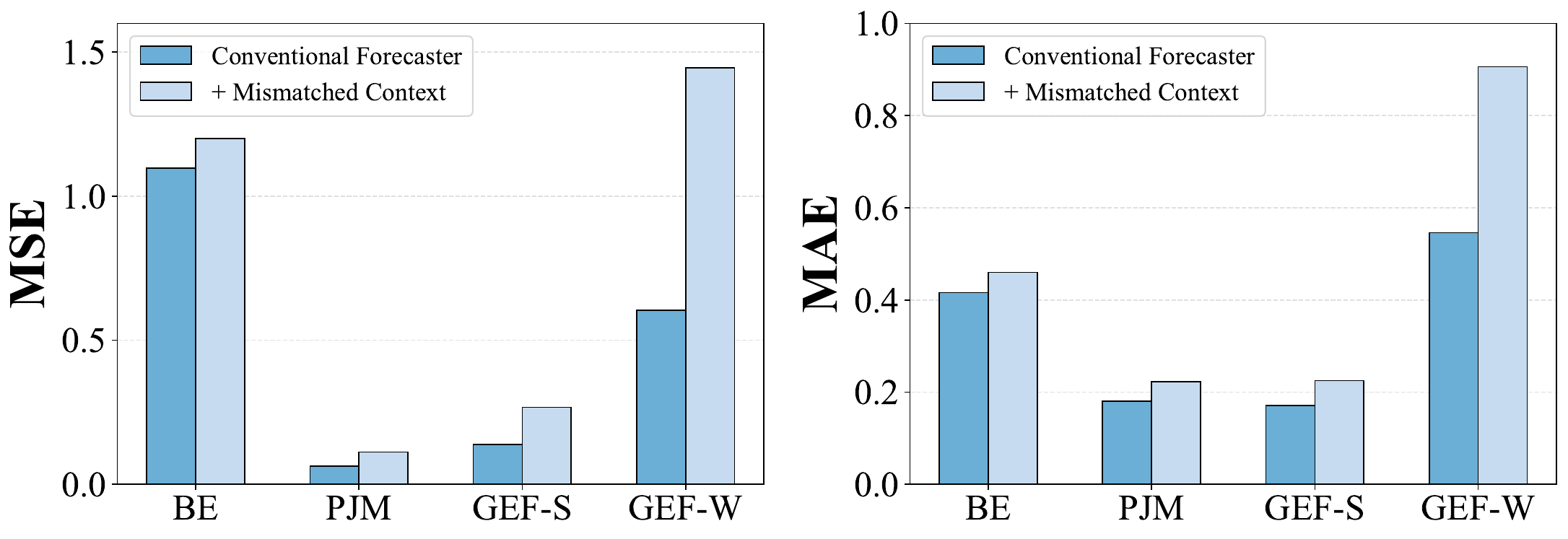}
    \caption{Impact of mismatched contextual features on TimeReasoner-based correction of baseline predictions.}
    \label{fig:mismatched-context}
\end{figure}

\paragraph{Finding 1: Context-aware forecasting improves overall predictive performance, but its benefits vary across individual forecasting instances.}
Comparing Groups A and B in Table~\ref{tab:context-reasoning-comparison}, contextual features generally improve forecasting performance, especially when TimeReasoner interprets how the current situation may affect future dynamics. However, this average gain does not hold for every instance. As shown by the winning rates in Table~\ref{tab:evidence-composition}, the numerical prior alone remains preferable for a meaningful subset of instances, while additional information brings limited gains or even degrades performance. For these cases, the numerical prior may already be sufficient, making further enrichment unnecessary.

\paragraph{Finding 2: Information utility varies across instances.}
Group C shows that the effect of information can differ across configurations within a single forecasting instance and across instances for the same configuration. For forecasting instance $I_i$ and information configuration $\mathbf{Z}_{i,k}$, let $\hat{\mathbf{Y}}_i^{(k)}$ denote the prediction obtained by augmenting $\hat{\mathbf{Y}}_i^{\mathrm{prior}}$ with $\mathbf{Z}_{i,k}$. We define information utility as
$\Delta_{i,k}=L(\hat{\mathbf{Y}}_i^{\mathrm{prior}},\mathbf{Y}_i)
-L(\hat{\mathbf{Y}}_i^{(k)},\mathbf{Y}_i)$,
where $\Delta_{i,k}>0$ indicates improvement and $\Delta_{i,k}<0$ degradation.
Table~\ref{tab:evidence-composition} shows that preferred information varies across instances and tasks. Figure~\ref{fig:mismatched-context} further shows that relevant context helps, whereas mismatched context offers little gain or may degrade performance. Overall, $\Delta_{i,k}$ varies with instance, source, and context quality, showing that available information is not always useful.
Taken together, these findings show that richer information is valuable overall, but its utility varies across instances. We use \emph{predictive evidence} to denote information supporting
forecasting decisions. 
Context and knowledge provide temporal-feature evidence, experience provides reasoning-experience evidence, and evolution-rule evidence maps patterns to suitable small forecasters whose outputs serve as numerical priors. This motivates studying instance-specific evidence requirements.

\begin{figure*}[t]
    \centering
    \includegraphics[width=0.98\textwidth]{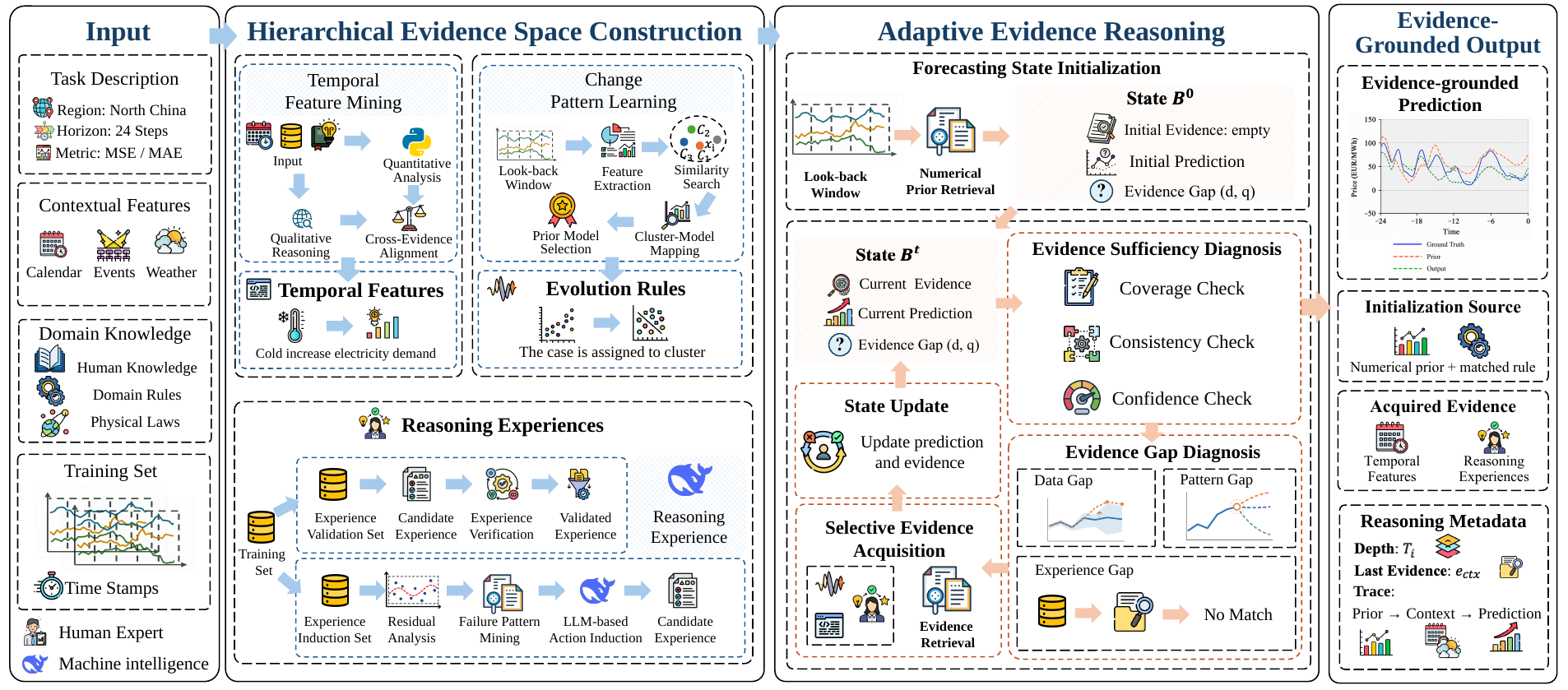}
    \caption{Overview of AdaCast. Available information forms a hierarchical candidate evidence space of temporal features, evolution rules, and reasoning experiences. A numerical prior initializes the prediction state. AdaCast adaptively diagnoses gaps, acquires evidence, and updates the state until stopping, returning the prediction, selected evidence, and reasoning trace.}
    \label{fig:framework}
\end{figure*}

\subsection{Instance-Level Predictive Heterogeneity}

The above findings reveal that forecasting instances can require different predictive evidence even within the same domain. A numerical prior is sufficient for some instances, whereas others depend on specific contextual features to explain changes from regular dynamics. Moreover, evidence that improves predictions for one instance may be redundant or misleading for another.
We term this phenomenon \emph{instance-level predictive heterogeneity}, operationalized as instance-level variation in predictive evidence requirements. The same evidence source may therefore offer different levels of support depending on the predictive conditions of each instance. We evaluate this variation under a fixed forecasting pipeline, fixed inference setting, and the same $K$ candidate evidence configurations for all instances. To characterize instance-level variation in information utility, we identify the lowest-error configuration for each forecasting instance:
\begin{equation}
    k_i^*=\arg\min_{k\in\{1,\ldots,K\}}
    L\!\left(\hat{\mathbf{Y}}_i^{(k)},\mathbf{Y}_i\right),
\end{equation}
where $\hat{\mathbf{Y}}_i^{(k)}$ is the prediction for instance $i$ under configuration $k$, $\mathbf{Y}_i$ is ground truth, $L$ is the loss, and $k_i^*$ identifies the lowest-error configuration.
Under the same pipeline, we compare the lowest-error choices among the four cumulative configurations in Table~\ref{tab:evidence-composition} to characterize instance-level variation in evidence utility. Since $\mathbf{Y}_i$ is unavailable at the forecasting origin, $k_i^*$ is used only retrospectively, not during inference.
These findings show why uniform information enrichment can miss the evidence needs of individual forecasting instances. This motivates adaptive evidence reasoning: prepare candidate evidence broadly, but reason selectively.

\section{The Proposed AdaCast}

\subsection{Overview}
Figure~\ref{fig:framework} illustrates AdaCast, which integrates hierarchical evidence construction with adaptive evidence reasoning. AdaCast organizes predictive evidence into temporal features, evolution rules, and reasoning experiences, and initializes each forecasting instance with a numerical prior. The forecasting state tracks the current prediction, acquired evidence, evidence-gap indicator, and remaining evidence requirements. Guided by this state, AdaCast iteratively acquires evidence and refines the prediction until evidence sufficiency, acquisition exhaustion, or the depth limit is reached. The final output comprises the refined prediction, selected evidence, and reasoning metadata. This design decouples comprehensive evidence preparation from instance-specific reasoning to address predictive heterogeneity.

\subsection{Hierarchical Evidence Space Construction}
AdaCast maintains three evidence libraries: a temporal-feature library, an
evolution-rule library, and a reasoning-experience library. Construction and
retrieval for each instance produce candidate evidence sets whose
union forms the candidate evidence space:
\begin{equation}
    {P}_i=
    {P}_i^{\mathrm{temp}}\cup
    {P}_i^{\mathrm{rule}}\cup
    {P}_i^{\mathrm{exp}},
\end{equation}
where ${P}_i$ is the candidate evidence space for instance $i$, and
${P}_i^{\mathrm{temp}}$, ${P}_i^{\mathrm{rule}}$, and
${P}_i^{\mathrm{exp}}$ are the sets retrieved from the corresponding
libraries ${L}^{\mathrm{temp}}$, ${L}^{\mathrm{rule}}$, and
${L}^{\mathrm{exp}}$, respectively.
Evolution-rule evidence is used during state initialization to select the
forecaster that produces the numerical prior. The adaptive
acquisition loop operates on ${P}_i^{\mathrm{temp}}\cup
{P}_i^{\mathrm{exp}}$.
The construction combines human expertise with machine intelligence. Human expertise provides task specifications, domain knowledge $\mathcal{K}_{\mathrm{dom}}$, and high-level constraints, while machine intelligence performs feature mining, pattern learning, quantitative verification, experience accumulation, and evidence retrieval.

\subsubsection{Temporal Feature Library}
The temporal feature library captures recurring factors that systematically affect the target series. Given the training data and domain information, an LLM first performs qualitative reasoning to identify candidate temporal effects, such as weather responses, calendar effects, and policy changes. In parallel, quantitative tools analyze their statistical support, effect size, and stability from historical observations. Cross-evidence alignment then integrates the two sources of evidence by retaining mutually supported factors, merging redundant findings, and removing unsupported or conflicting ones. The resulting verified temporal features are stored in ${L}^{\mathrm{temp}}$ and provide reusable evidence for subsequent forecasting instances.
\begin{algorithm}[t]
    \caption{Evidence Construction and Reasoning}
    \label{alg:evidence-loop}
    \begin{algorithmic}[1]
        \Require ${D}_{\mathrm{tr}},{D}_{\mathrm{val}},{I}_i,\mathcal{K}_{\mathrm{dom}},{M},T_{\max}$
        \Ensure Final state $B_i^{(T_i)}$, trace $\tau_i^{(T_i)}$, reason $r_i$
        \State ${L} \gets
        \Call{ConstructLibraries}{{D}_{\mathrm{tr}},
        {D}_{\mathrm{val}},\mathcal{K}_{\mathrm{dom}},{M}}$
        \State $({P}_i,e_i^{\mathrm{num}}) \gets
        \Call{ConstructEvidence}{{I}_i,{L},{M}}$
        \State $(E_i^{(0)},\hat{\mathbf{Y}}_i^{(0)},\tau_i^{(0)}) \gets
        \Call{Initialize}{{Q}_i,e_i^{\mathrm{num}}}$
        \For{$t=0,\ldots,T_{\max}$}
            \State $(d_i^{(t)},q_i^{(t)},\mathbf{s}_i^{(t)}) \gets
            \Call{Diagnose}{E_i^{(t)},\hat{\mathbf{Y}}_i^{(t)},\mathbf{X}_i,{Q}_i}$
            \State Form $B_i^{(t)}$ by~\eqref{eq:forecasting-state} and
            record $\mathbf{s}_i^{(t)}$ in $\tau_i^{(t)}$
            \State \textbf{if} $d_i^{(t)}=0$ \textbf{then}
            $r_i\gets\textsc{Sufficient}$ \textbf{and break}
            \State \textbf{if} $t=T_{\max}$ \textbf{then}
            $r_i\gets\textsc{Max-Depth}$ \textbf{and break}
            \State $a_i^{(t)} \gets
            \Call{SelectAction}{B_i^{(t)},{Q}_i,
            {P}_i^{\mathrm{temp}}\cup{P}_i^{\mathrm{exp}}}$
            \State \textbf{if} $a_i^{(t)}=\mathrm{STOP}$ \textbf{then}
            $r_i\gets\textsc{No-Evidence}$ \textbf{and break}
            \State $e_i^{(t+1)} \gets
            \Call{RetrieveAndVerify}{a_i^{(t)},
            {P}_i^{\mathrm{temp}}\cup{P}_i^{\mathrm{exp}}}$
            \State $(E_i^{(t+1)},\hat{\mathbf{Y}}_i^{(t+1)},\tau_i^{(t+1)}) \gets
            \Call{Update}{B_i^{(t)},\tau_i^{(t)},e_i^{(t+1)},{Q}_i}$
        \EndFor
        \State $T_i\gets t$
        \State \Return
        $B_i^{(T_i)},\tau_i^{(T_i)},r_i$
    \end{algorithmic}
\end{algorithm}
\subsubsection{Evolution Rule Library}
The evolution rule library stores recurring change patterns and rules for
selecting a suitable forecaster for each instance.
For each historical look-back window, AdaCast builds a case
representation from scale, trend, seasonality, volatility, and recent
changes. Similarity search groups similar cases into clusters. Validation
performance within each cluster identifies the most reliable forecaster for
each change pattern. These mappings and their
validation records form ${L}^{\mathrm{rule}}$.
For each forecasting instance, the current representation is matched to a
cluster, and the prior model is selected by:
\begin{equation}
    m_i^* = \arg\min_{m\in{M}}
    \widehat{R}\bigl(m \mid \operatorname{cl}(z_i)\bigr),
    \qquad
    \hat{\mathbf{Y}}_i^{\mathrm{prior}} = m_i^*(\mathbf{X}_i),
\end{equation}
where ${M}=\{m_1,\ldots,m_J\}$ is the pool of $J$ candidate small
forecasters, $z_i$ represents the current look-back window, and
$\operatorname{cl}(z_i)$ is its matched cluster. The validation error
$\widehat{R}$ is estimated from cases in that cluster. The selected forecaster
$m_i^*$ produces the numerical prior $\hat{\mathbf{Y}}_i^{\mathrm{prior}}$
from the observed history $\mathbf{X}_i$. For instance $i$, the
matched rule, selected model, similar cases, and validation performance form
${P}_i^{\mathrm{rule}}$. The prediction produced by the selected model
is treated separately as the numerical prior.

\subsubsection{Reasoning Experience Library}
Previous LLM-driven forecasting methods have explored experience accumulation by converting past forecasting cases into reusable textual memories~\cite{tao2026memcast}. While effective for transferring past knowledge, such experience mainly serves as reasoning guidance, leaving numerical prediction correction largely dependent on free-form LLM generation. As a result, the correction process can be difficult to constrain, reproduce, and verify quantitatively. AdaCast therefore adopts a different action-based design that separates reasoning from numerical execution. For each completed training case, prior-residual analysis first identifies systematic errors in the numerical prior. The LLM then generates an explicit correction action based on the case pattern, supporting evidence, and error location, rather than directly producing revised values. Deterministic tools execute the action, and only corrections that improve the original prior are retained in ${L}^{\mathrm{exp}}$. For a new instance, similar verified experiences are retrieved to form ${P}_i^{\mathrm{exp}}$, providing explicit, executable, and empirically validated guidance for prediction correction. 
The action-based design described here concerns offline experience construction.

\subsection{Adaptive Evidence Reasoning}
Algorithm~\ref{alg:evidence-loop} summarizes evidence space construction and adaptive evidence reasoning. AdaCast constructs three evidence libraries offline and initializes each instance with a candidate evidence space and a numerical prior. It iteratively diagnoses evidence sufficiency and remaining gaps, acquiring evidence and refining predictions as needed. The state after diagnosis at step $t$ is:
\begin{equation}
    B_i^{(t)}=\left(E_i^{(t)},
    \hat{\mathbf{Y}}_i^{(t)},d_i^{(t)},q_i^{(t)}\right),
    \label{eq:forecasting-state}
\end{equation}
where $B_i^{(t)}$ denotes the forecasting state of instance $i$ at step $t$,
$E_i^{(t)}\subseteq
{P}_i^{\mathrm{temp}}\cup{P}_i^{\mathrm{exp}}$ contains acquired
evidence, and $\hat{\mathbf{Y}}_i^{(t)}$ is the current prediction.
The binary indicator $d_i^{(t)}\in\{0,1\}$ denotes whether further evidence is
needed, and $q_i^{(t)}$ describes the missing support or unresolved conflicts.
The numerical prior and its provenance are retained separately as the
initialization source. Diagnostic scores and explanations are recorded in the
reasoning trace $\tau_i^{(t)}$, rather than as a separate confidence field in
the forecasting state.

\subsubsection{Forecasting State Initialization}
Numerical prior retrieval selects a forecasting model based on the cluster assignment of the current look-back window. AdaCast initializes the acquired evidence and prediction as:
\begin{equation}
    E_i^{(0)}=\varnothing,\qquad
    \hat{\mathbf{Y}}_i^{(0)}=\hat{\mathbf{Y}}_i^{\mathrm{prior}},
\end{equation}
where $E_i^{(0)}$ is empty because no additional evidence from temporal features or reasoning experiences has yet been acquired, and
$\hat{\mathbf{Y}}_i^{\mathrm{prior}}$ denotes the retrieved numerical prediction.
This prediction and its matched-rule provenance form the initial numerical
evidence $e_i^{\mathrm{num}}$, retained separately as the initialization source.
The first diagnostic assessment supplies $d_i^{(0)}$ and $q_i^{(0)}$ before
any additional evidence is acquired. An unchanged prior may be accepted when
the assessment finds no material evidence gap.

\subsubsection{Evidence Sufficiency Diagnosis}
Given the current prediction, acquired evidence, and observable history, an LLM
performs a structured assessment:
\begin{equation}
\left(d_i^{(t)},q_i^{(t)},\mathbf{s}_i^{(t)}\right)
={D}_{\theta_{\mathrm{suf}}}^{\mathrm{suf}}
\left(E_i^{(t)},\hat{\mathbf{Y}}_i^{(t)},\mathbf{X}_i,{Q}_i\right),
\end{equation}
where $\theta_{\mathrm{suf}}$ specifies the prompted diagnostic module and
$\mathbf{s}_i^{(t)}\in[0,1]^3$ contains auxiliary coverage,
consistency, and confidence scores. The \emph{coverage check} examines whether key prediction claims are 
adequately supported, while the \emph{consistency check} identifies 
conflicts within the evidence and between the evidence and the prediction. 
The \emph{confidence check} further assesses the overall strength of 
evidential support.
The LLM jointly considers these checks and returns $d_i^{(t)}=0$ when 
the prediction is sufficiently supported with no significant evidence 
gaps or conflicts, and $d_i^{(t)}=1$ otherwise. The controller ensures consistency between the evidence gap indicator 
and its description, which must be empty for a closed gap and identify 
missing support or unresolved conflicts for an open gap.

\subsubsection{Evidence Gap Diagnosis}
The same assessment returns a natural-language gap description:
\begin{equation}
    d_i^{(t)}=0\quad\Longleftrightarrow\quad q_i^{(t)}=\epsilon,
\end{equation}
where $\epsilon$ denotes an empty description. An open gap
specifies the uncertainty and what additional evidence could resolve it.
Examples include a \emph{data gap} arising from inadequate support for 
the prior, a \emph{pattern gap} involving unclear trends or turning 
points, and an \emph{experience gap} reflecting weak historical support. 
These categories are illustrative rather than mandatory output labels. The description may combine several concerns and guide acquisition without prescribing a fixed retrieval order.

\subsubsection{State Update}
State update combines evidence acquisition, integration, and stopping. Given
the current gap, the acquisition policy selects an available retrieval action
or stops when no useful evidence remains:
\begin{equation}
    a_i^{(t)}=\pi_{\theta_{\mathrm{acq}}}^{\mathrm{acq}}
    \left(B_i^{(t)},q_i^{(t)},
    {A}_i^{(t)}\cup\{\mathrm{STOP}\}\right),
\end{equation}
where $\theta_{\mathrm{acq}}$ parameterizes the acquisition module, ${A}_i^{(t)}$ denotes the available retrieval actions for unselected evidence, and $a_i^{(t)}$ is the action selected at step $t<T_{\max}$. The special action $\mathrm{STOP}$ indicates that no useful retrieval action remains. Selection prioritizes gap relevance and availability at the forecasting origin. After retrieval, AdaCast updates the acquired evidence and prediction:
\begin{equation}
    E_i^{(t+1)}=E_i^{(t)}\cup\{e_i^{(t+1)}\},\quad
    \hat{\mathbf{Y}}_i^{(t+1)}={U}_{\phi}
    \left(B_i^{(t)},e_i^{(t+1)},{Q}_i\right),
\end{equation}
where $e_i^{(t+1)}$ denotes the newly retrieved evidence and $\phi$ parameterizes the prediction updater ${U}_{\phi}$. Guided by historical correction actions, ${U}_{\phi}$ integrates new evidence to assess or refine the prediction, with the reasoning outcomes recorded in $\tau_i^{(t+1)}$. The updated evidence and prediction undergo sufficiency diagnosis, yielding a new gap indicator to construct $B_i^{(t+1)}$. The reasoning depth is:
\begin{equation}
    \begin{aligned}
    T_i = \min\!\bigl(&
    \{t\leq T_{\max}:d_i^{(t)}=0\}\ \cup\\
    &\{t<T_{\max}:a_i^{(t)}=\mathrm{STOP}\}\cup\{T_{\max}\}\bigr),
    \end{aligned}
\end{equation}
where $T_i$ is the realized reasoning depth for instance $i$ and $T_{\max}$
is the maximum allowed depth. Only $d_i^{(t)}=0$ indicates evidence sufficiency, whereas evidence 
exhaustion or reaching the reasoning depth limit may leave the gap 
unresolved.

\subsection{Evidence-Grounded Output}
At the final state $B_i^{(T_i)}$, AdaCast applies the task constraints to the current prediction and obtains $\hat{\mathbf{Y}}_i^{*}$.  The system returns three outputs: the final prediction, the selected evidence $E_i^{(T_i)}$, and reasoning information. The  evidence records acquired temporal features and reasoning experiences, while the numerical prior is reported separately as the initialization source.
The numerical prior retains the  model and matched evolution rule for provenance. The information includes reasoning depth, stopping reason, acquired evidence, diagnostic scores, and the full state-update trace. Each numerical correction records the affected horizon, before-and-after values, supporting evidence, and rationale. Together, these outputs enable inspection of instance-specific evidence and reasoning trajectories.

\section{Experiments}

\subsection{Experiment Setup}

\begin{table*}[t]
    \centering
    \caption{Overall forecasting performance under long-term and short-term
    settings. Lower is better. Best results are in bold and second-best results
    are \underline{underlined}.}
    \label{tab:overall}
    \fontsize{5.6}{6.4}\selectfont
    \setlength{\tabcolsep}{1.6pt}

    \resizebox{\linewidth}{!}{%
    \begin{tabular}{l|cc|cc|cc|cc|cc|cc|cc|cc|cc|cc}
        \toprule
        \multirow{3}{*}{Models}
        & \multicolumn{10}{c|}{Short-term Forecasting}
        & \multicolumn{10}{c}{Long-term Forecasting} \\
        \cmidrule(lr){2-11}\cmidrule(lr){12-21}

        & \multicolumn{2}{c|}{BE}
        & \multicolumn{2}{c|}{PJM}
        & \multicolumn{2}{c|}{DE}
        & \multicolumn{2}{c|}{FR}
        & \multicolumn{2}{c|}{NP}
        & \multicolumn{2}{c|}{GEF-S}
        & \multicolumn{2}{c|}{GEF-W}
        & \multicolumn{2}{c|}{GEF-L}
        & \multicolumn{2}{c|}{GEF-E}
        & \multicolumn{2}{c}{GEF-P} \\

        & MSE & MAE
        & MSE & MAE
        & MSE & MAE
        & MSE & MAE
        & MSE & MAE
        & MSE & MAE
        & MSE & MAE
        & MSE & MAE
        & MSE & MAE
        & MSE & MAE \\
        \midrule

        ARIMA
        & 1.978 & 0.814
        & 0.907 & 0.710
        & 3.269 & 1.076
        & 6.410 & 1.189
        & 1.798 & 0.801
        & 0.396 & 0.436
        & 2.139 & 1.077
        & 1.188 & 0.770
        & 0.698 & 0.622
        & 2.113 & 0.738 \\

        Prophet
        & 2.321 & 0.918
        & 0.410 & 0.500
        & 2.103 & 0.986
        & 6.831 & 1.280
        & 0.707 & 0.583
        & 0.254 & 0.346
        & 1.336 & 0.939
        & 0.673 & 0.630
        & 0.212 & 0.339
        & 0.511 & 0.416 \\

        DLinear
        & 1.697 & 0.677
        & 0.286 & 0.387
        & 1.000 & 0.699
        & 6.369 & 1.000
        & 0.431 & 0.446
        & 0.243 & 0.283
        & 1.243 & 0.871
        & 0.343 & 0.430
        & 0.180 & 0.307
        & 0.352 & 0.353 \\

        ConvTimeNet
        & 1.482 & 0.581
        & 0.226 & 0.342
        & 0.964 & 0.665
        & 5.376 & 0.800
        & 0.393 & 0.411
        & 0.207 & 0.240
        & 1.173 & 0.891
        & 0.345 & 0.420
        & 0.148 & 0.265
        & 0.369 & 0.349 \\

        PatchTST
        & 1.905 & 0.647
        & 0.190 & 0.323
        & 0.983 & 0.666
        & 5.021 & 0.740
        & 0.454 & 0.441
        & 0.209 & 0.272
        & 1.215 & 0.900
        & 0.342 & 0.432
        & 0.144 & 0.264
        & \underline{0.310} & 0.319 \\

        iTransformer
        & 1.684 & 0.569
        & 0.238 & 0.344
        & 1.298 & 0.697
        & 6.066 & 0.869
        & 0.373 & 0.404
        & 0.222 & 0.272
        & 1.267 & 0.906
        & 0.327 & 0.414
        & 0.143 & 0.260
        & 0.362 & 0.342 \\

        TimeXer
        & 1.437 & 0.502
        & 0.197 & 0.318
        & 1.009 & 0.708
        & 5.578 & 0.827
        & 0.412 & 0.416
        & 0.214 & 0.276
        & 1.227 & 0.895
        & 0.313 & 0.408
        & 0.137 & 0.257
        & \textbf{0.309} & 0.319 \\

        TimesFM
        & 1.349 & 0.510
        & 0.207 & 0.324
        & 0.967 & 0.660
        & 4.580 & 0.651
        & 0.327 & 0.371
        & 0.267 & 0.261
        & 1.620 & 0.948
        & 0.356 & 0.422
        & 0.160 & 0.278
        & 0.381 & 0.336 \\

        Sundial
        & 1.478 & 0.513
        & 0.201 & 0.324
        & 1.155 & 0.700
        & 6.105 & 0.682
        & 0.362 & 0.378
        & 0.234 & 0.249
        & 1.318 & 0.901
        & 0.375 & 0.440
        & 0.158 & 0.276
        & 0.409 & 0.345 \\

        Time-LLM
        & 1.758 & 0.701
        & 0.253 & 0.368
        & 1.025 & 0.707
        & 6.450 & 0.971
        & 0.422 & 0.447
        & 0.211 & 0.266
        & 1.090 & 0.852
        & 0.358 & 0.440
        & 0.191 & 0.322
        & 0.361 & 0.347 \\

        TokenCast
        & 1.485 & 0.547
        & 0.215 & 0.319
        & 0.973 & 0.702
        & 6.363 & 0.961
        & 0.412 & 0.411
        & 0.182 & \underline{0.197}
        & 1.125 & 0.830
        & 0.477 & 0.529
        & 0.572 & 0.576
        & 0.830 & 0.475 \\

        S$^2$IP-LLM
        & 1.591 & 0.567
        & 0.237 & 0.339
        & 1.315 & 0.722
        & 5.765 & 0.888
        & 0.389 & 0.391
        & 0.225 & 0.263
        & 1.158 & 0.892
        & 0.343 & 0.421
        & 0.151 & 0.280
        & 0.440 & 0.391 \\

        PromptCast
        & 1.870 & 0.637
        & 0.316 & 0.454
        & 1.229 & 0.708
        & 7.302 & 1.173
        & 0.565 & 0.449
        & 0.358 & 0.285
        & 1.543 & 0.934
        & 0.429 & 0.469
        & 0.268 & 0.370
        & 0.422 & 0.374 \\

        TimeReasoner
        & 1.299 & 0.466
        & \underline{0.168} & 0.302
        & 1.082 & 0.760
        & 4.644 & 0.650
        & 0.368 & 0.386
        & 0.216 & 0.262
        & 1.219 & 0.894
        & 0.346 & 0.431
        & 0.168 & 0.285
        & 0.369 & 0.351 \\

        TimeSeriesScientist
        & 2.057 & 0.712
        & 0.302 & 0.439
        & 1.028 & 0.673
        & 5.977 & 1.033
        & 0.606 & 0.476
        & 0.206 & 0.237
        & 1.155 & 0.874
        & 0.331 & 0.416
        & 0.131 & \underline{0.252}
        & 0.350 & 0.343 \\

        AlphaCast
        & 1.484 & 0.510
        & 0.176 & \underline{0.292}
        & 1.043 & 0.662
        & 5.318 & 0.740
        & \underline{0.316} & 0.365
        & 0.207 & 0.247
        & 1.092 & 0.855
        & 0.332 & 0.415
        & 0.137 & 0.259
        & 0.349 & 0.340 \\

        \midrule

        AdaCast Initial State
        & \underline{1.254} & \underline{0.444}
        & 0.171 & 0.293
        & \underline{0.746} & \underline{0.587}
        & \underline{4.188} & \textbf{0.531}
        & 0.322 & \underline{0.321}
        & \underline{0.169} & \underline{0.197}
        & \underline{1.078} & \underline{0.804}
        & \underline{0.258} & \textbf{0.353}
        & \underline{0.120} & \textbf{0.244}
        & 0.384 & \underline{0.271} \\

        \textbf{AdaCast}
        & \textbf{1.206} & \textbf{0.429}
        & \textbf{0.135} & \textbf{0.269}
        & \textbf{0.647} & \textbf{0.543}
        & \textbf{4.109} & \underline{0.555}
        & \textbf{0.290} & \textbf{0.319}
        & \textbf{0.151} & \textbf{0.183}
        & \textbf{0.892} & \textbf{0.721}
        & \textbf{0.256} & \underline{0.354}
        & \textbf{0.118} & \textbf{0.244}
        & 0.378 & \textbf{0.270} \\

        \bottomrule
    \end{tabular}
    }
\end{table*}

\subsubsection{Datasets}
We evaluate AdaCast across multiple public forecasting benchmarks. The electricity price forecasting (EPF) benchmark contains six 
years of hourly data from five markets: EPEX Belgium (BE), PJM 
Interconnection (PJM), EPEX Germany (DE), EPEX France (FR), and Nord 
Pool (NP). Each dataset provides day-ahead electricity prices and two 
market-specific exogenous variables related to load or power generation 
\citep{lago2021forecasting}. The GEFCom2014 benchmark
covers solar power (GEF-S), wind power (GEF-W), electricity load (GEF-L), 
and electricity price (GEF-P) prediction \citep{hong2016gefcom2014}, 
along with an extended load prediction task (GEF-E) \citep{ziel2016lasso}. 
Its exogenous variables include temperature observations, numerical 
weather predictions, and load predictions.

\subsubsection{Baselines}
Table~\ref{tab:overall} summarizes five groups of baselines. 
\emph{Statistical methods} include ARIMA~\citep{box2015time} and Prophet
\citep{taylor2018forecasting}, which model trend and seasonality. 
\emph{Task-specific forecasters} include DLinear 
\citep{zeng2023transformers} with decomposition-based linear mappings,
ConvTimeNet \citep{cheng2025convtimenet} with hierarchical convolutional
modeling, PatchTST \citep{Yuqietal-2023-PatchTST} with channel-independent
patch representations, iTransformer \citep{liuitransformer} with variate-wise
tokens, and TimeXer \citep{wang2024timexer} with
attention between endogenous and exogenous variables. 
\emph{Foundation models} include TimesFM \citep{das2024decoder} with 
a decoder-only architecture and Sundial \citep{liu2025sundial} with 
flow-based modeling. \emph{LLM-based forecasters} comprise Time-LLM
\citep{jintime} with model reprogramming, TokenCast \citep{tao2025values}
with discrete representations, S$^2$IP-LLM \citep{pan2024s} with semantic
anchors, and PromptCast \citep{xue2023promptcast} with textual representations.
Finally, \emph{reasoning and agentic methods} include
TimeReasoner \citep{cheng2025can}, TimeSeriesScientist 
\citep{zhao2025timeseriesscientist} with multi-agent collaboration, and 
AlphaCast \citep{zhang2025alphacast} with reflective reasoning.

\begin{table*}[t]
  \centering
  \caption{Ablation study on candidate evidence space construction, state-evolving acquisition, and adaptive sufficiency. }
  \label{tab:ablation}
  \resizebox{\textwidth}{!}{%
  \begin{tabular}{l|cc|cc|cc|cc|cc|cc|cc|cc|cc|cc}
    \toprule
    \multirow{3}{*}{Variants}
      & \multicolumn{10}{c|}{Short-term Forecasting}
      & \multicolumn{10}{c}{Long-term Forecasting} \\
    \cmidrule(lr){2-11}\cmidrule(lr){12-21}
      & \multicolumn{2}{c|}{BE} & \multicolumn{2}{c|}{PJM}
      & \multicolumn{2}{c|}{DE} & \multicolumn{2}{c|}{FR}
      & \multicolumn{2}{c|}{NP} & \multicolumn{2}{c|}{GEF-S}
      & \multicolumn{2}{c|}{GEF-W} & \multicolumn{2}{c|}{GEF-L}
      & \multicolumn{2}{c|}{GEF-E} & \multicolumn{2}{c}{GEF-P} \\
      & MSE & MAE & MSE & MAE & MSE & MAE & MSE & MAE & MSE & MAE
      & MSE & MAE & MSE & MAE & MSE & MAE & MSE & MAE & MSE & MAE \\
    \midrule

    w/o Adaptive Sufficiency
      & 1.295 & \underline{0.451}
      & \underline{0.149} & \underline{0.290}
      & 0.705 & 0.588
      & 4.453 & 0.604
      & 0.310 & 0.343
      & 0.166 & 0.199
      & 1.050 & 0.814
      & 0.273 & 0.386
      & \underline{0.127} & 0.258
      & 0.403 & \underline{0.287} \\

    w/o State-Evolving Acquisition
      & 1.376 & 0.491
      & 0.155 & 0.308
      & 0.707 & 0.595
      & 4.531 & 0.601
      & 0.313 & 0.353
      & 0.171 & 0.198
      & 1.102 & 0.867
      & 0.287 & 0.388
      & \underline{0.127} & 0.271
      & 0.417 & 0.290 \\

    w/o Candidate Evidence Space Construction
      & \underline{1.277} & 0.461
      & 0.151 & 0.291
      & \underline{0.682} & \underline{0.576}
      & \underline{4.293} & \underline{0.575}
      & \underline{0.304} & \underline{0.328}
      & \underline{0.156} & \underline{0.196}
      & \underline{1.031} & \underline{0.809}
      & \underline{0.272} & \underline{0.370}
      & \textbf{0.118} & \underline{0.255}
      & \underline{0.400} & \underline{0.287} \\

    \midrule

    \textbf{AdaCast}
      & \textbf{1.206} & \textbf{0.429}
      & \textbf{0.135} & \textbf{0.269}
      & \textbf{0.647} & \textbf{0.543}
      & \textbf{4.109} & \textbf{0.555}
      & \textbf{0.290} & \textbf{0.319}
      & \textbf{0.151} & \textbf{0.183}
      & \textbf{0.892} & \textbf{0.721}
      & \textbf{0.256} & \textbf{0.354}
      & \textbf{0.118} & \textbf{0.244}
      & \textbf{0.378} & \textbf{0.270} \\

    \bottomrule
  \end{tabular}
  }
\end{table*}

\subsubsection{Implementation Details}

We use DeepSeek V4 Flash~\cite{xu2026deepseek} for all LLM components via the official API, with a temperature of 0.6, a top-$p$ of 0.7, and a maximum generation length of 16{,}384 tokens unless otherwise specified. Numerical forecasters are implemented in PyTorch and trained with Adam following official settings. The look-back and forecasting horizons are (96, 96) for long-term tasks and (168, 24) for short-term tasks. We evaluate performance using MSE and MAE.
AdaCast uses a human--AI interaction harness to specify forecasting tasks, evaluation criteria, and domain knowledge. The training set supports evidence library construction, while the validation set enables cluster-wise performance estimation and prompt calibration. During testing, AdaCast generates the numerical prior through rule-guided forecaster selection and refines it through adaptive evidence reasoning.

\subsection{Forecasting Performance}
Table~\ref{tab:overall} comprehensively compares forecasting performance across multiple benchmarks under short-term and long-term settings. Overall, AdaCast achieves superior performance in most settings, while its initial forecasting state remains competitive against existing baselines, further confirming the effectiveness of adaptive evidence reasoning. Notably, conventional baselines such as TimeXer remain competitive on specific datasets (e.g., GEF-P), indicating that different temporal domains may favor different forecasting mechanisms. Furthermore, the varying improvements over the initial forecasting state suggest that the predictive utility of additional evidence is not uniform across diverse forecasting contexts. This observation motivates adaptive evidence utilization rather than indiscriminate information enrichment. Unlike methods relying on predefined information integration, AdaCast dynamically identifies remaining evidence gaps and selectively integrates relevant evidence according to the evolving forecasting state.

\subsection{Ablation Study of Key Component}

Table~\ref{tab:ablation} investigates the contributions of three components of AdaCast. Overall, removing any component degrades performance across most datasets. Notably, removing state-evolving acquisition generally causes the largest degradation, highlighting the importance of dynamically selecting evidence according to the evolving forecasting state. Removing candidate evidence space construction compromises performance, demonstrating the importance of preparing diverse predictive evidence. Furthermore, degradation without adaptive sufficiency suggests that continued evidence acquisition does not necessarily yield better predictions. These results validate our design of comprehensive evidence preparation, state-aware evidence selection, and adaptive reasoning termination.

\subsection{Exploration Analysis}

\subsubsection{Effect of Evidence Type}
\begin{figure}[t]
    \centering
    \includegraphics[width=1\linewidth]{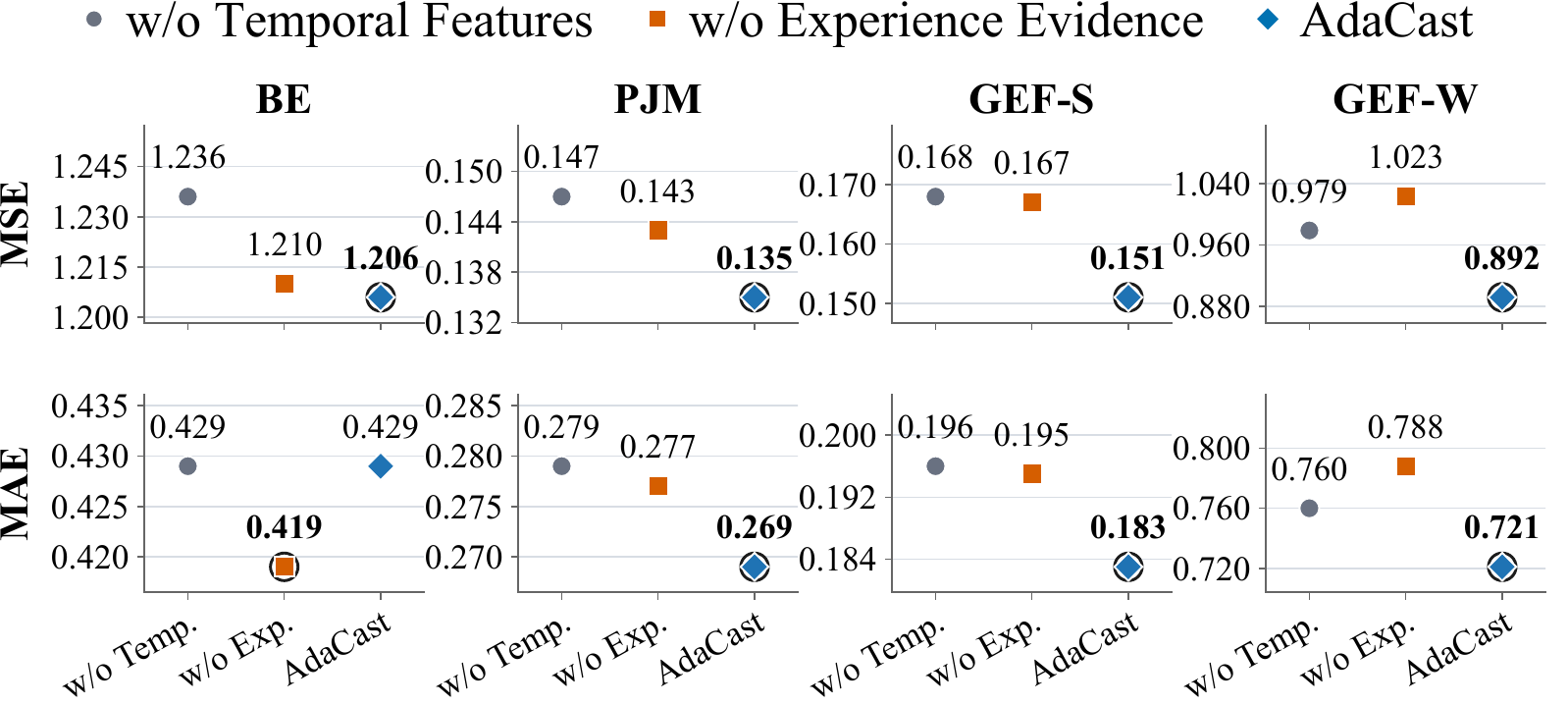}
    \caption{Effect of removing evidence from temporal features and reasoning experiences.}
    \label{fig:evidence-source-ablation}
\end{figure}

As shown in Figure~\ref{fig:evidence-source-ablation}, incorporating temporal features and reasoning experiences improves forecasting in most settings. Notably, substantial gains on GEF-W when both evidence types are retained indicate their complementary contributions. However, removing reasoning experiences slightly reduces absolute error on BE, suggesting that additional evidence is not universally beneficial. Moreover, their relative contributions vary across datasets, implying context-dependent predictive utility. These observations highlight the importance of selectively integrating relevant evidence rather than uniformly enriching predictive information. Overall, these results validate AdaCast's motivation and highlight the necessity of adaptive evidence reasoning.

\begin{figure}[t]
    \centering
    \includegraphics[width=\linewidth]{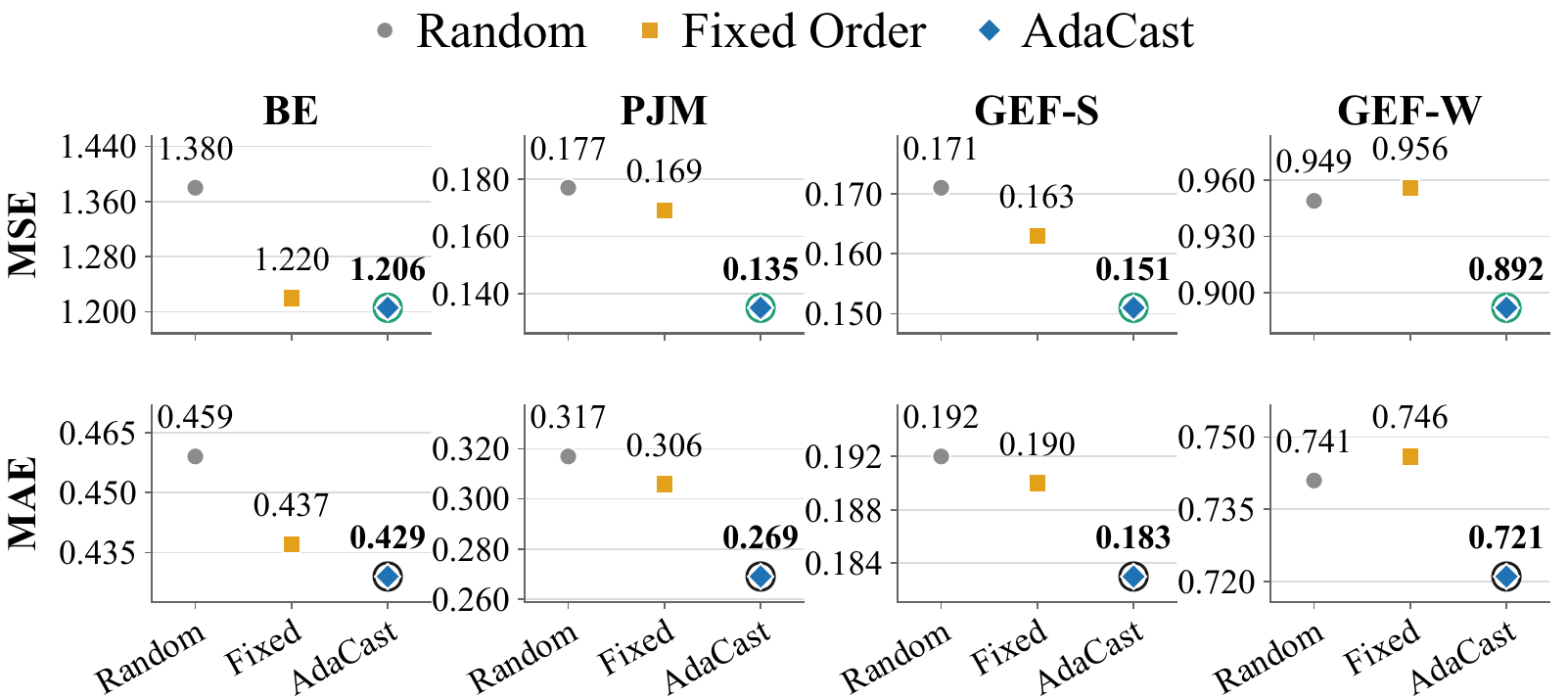}
    \caption{Forecasting performance under different evidence-acquisition
    policies. }
    \label{fig:acquisition-policy}
\end{figure}

\subsubsection{Effect of Acquisition Policy}
As shown in Figure~\ref{fig:acquisition-policy}, AdaCast consistently outperforms fixed-order and random acquisition policies across datasets, demonstrating the effectiveness of adaptive evidence selection over predefined or unguided acquisition. Notably, greater improvements on BE and GEF-W suggest that forecasting performance in these domains is particularly sensitive to evidence selection. Although fixed-order acquisition generally outperforms random selection, indicating the importance of evidence ordering, it remains limited in accommodating instance-specific evidence requirements. These results further highlight the importance of adapting evidence acquisition to the evolving forecasting state.

\subsubsection{Effect of Reasoning Backbone}

\begin{figure}
    \centering
    \includegraphics[width=1\linewidth]{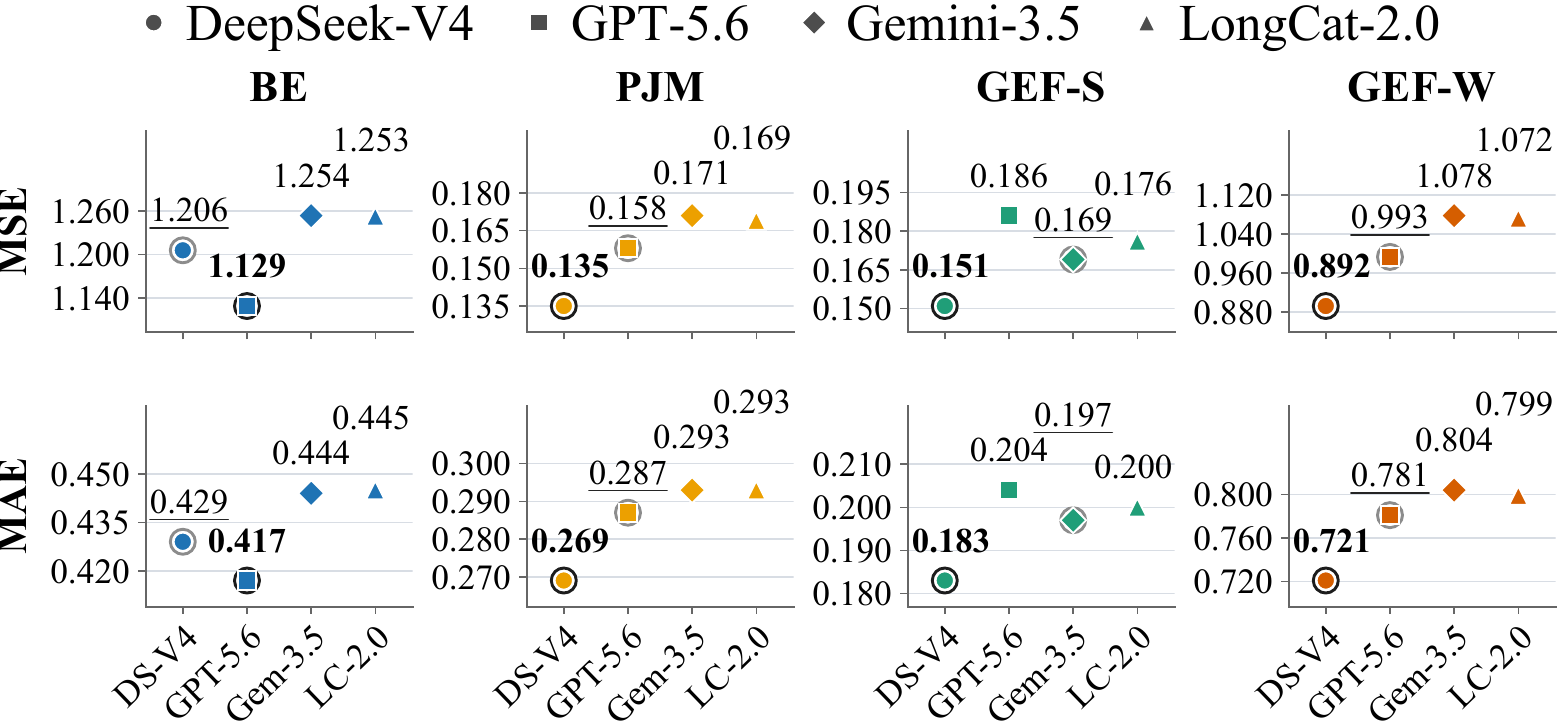}
    \caption{Forecasting performance comparison across models with different reasoning backbones.}
    \label{fig:reasoning-backbone-variants}
\end{figure}

As shown in Figure~\ref{fig:reasoning-backbone-variants}, the choice of reasoning backbone affects forecasting performance. Deep-Seek V4 Flash achieves superior performance across most datasets, while GPT-5.6 demonstrates advantages in specific settings. Moreover, the gains over the initial numerical prior vary across backbones, with Gemini-3.5 yielding negligible improvements at the reported precision. These results indicate that the effectiveness of evidence-driven prediction refinement depends on the reasoning capabilities of the underlying LLM, highlighting the importance of backbone selection for adaptive evidence reasoning.

\subsubsection{Effect of Reasoning Depth}
\begin{figure}[t]
    \centering
    \includegraphics[width=1\linewidth]{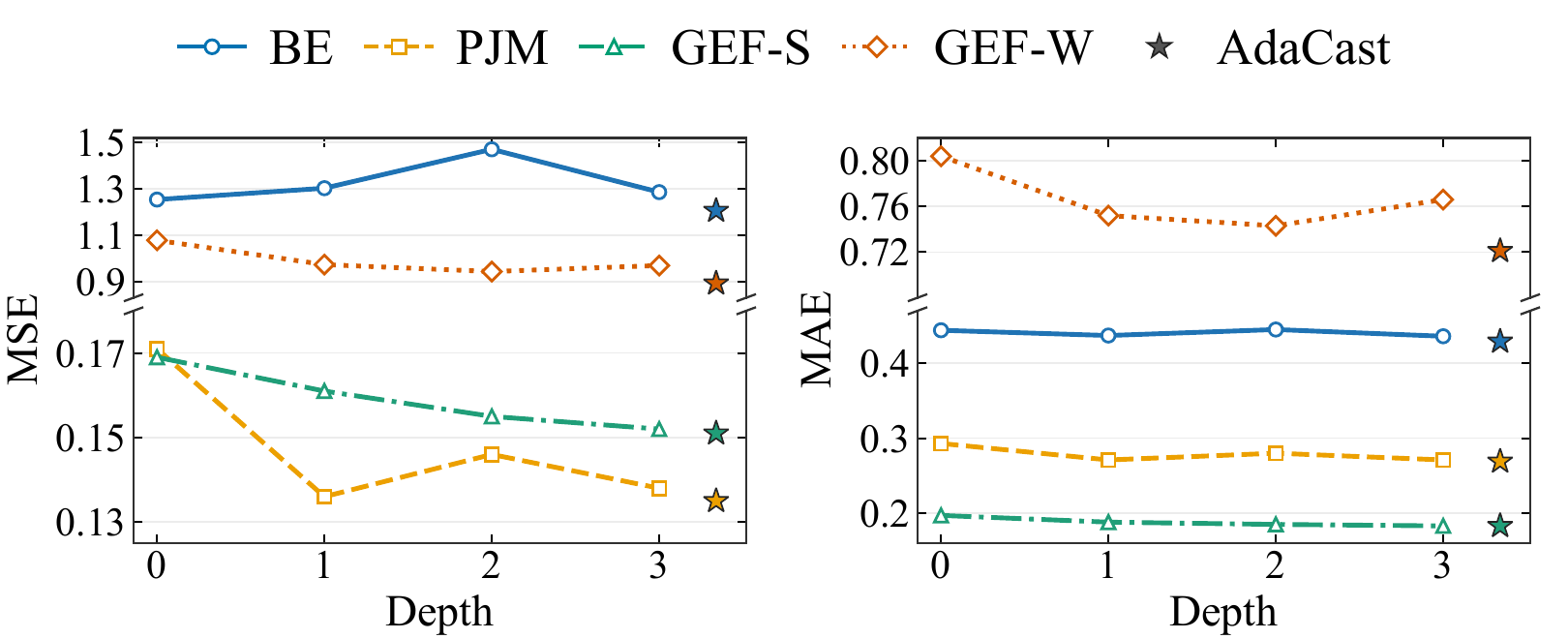}
    \caption{Comparison of forecasting performance under different fixed reasoning depths across datasets.}
    \label{fig:fixed-reasoning-depth}
\end{figure}

As shown in Figure~\ref{fig:fixed-reasoning-depth}, forecasting performance does not consistently improve with increasing reasoning depth, and the optimal depth varies across datasets. While deeper reasoning can improve predictions, excessive reasoning may introduce redundant or irrelevant evidence. In contrast, AdaCast consistently outperforms fixed-depth strategies by adaptively terminating reasoning according to evidence sufficiency. These results demonstrate the effectiveness of adaptive stopping in avoiding unnecessary reasoning while improving forecasting performance.


\subsection{Adaptive Strategy Analysis}
\subsubsection{Evidence Type Preference}
\begin{figure}[t]
    \centering
    \includegraphics[width=1\linewidth]{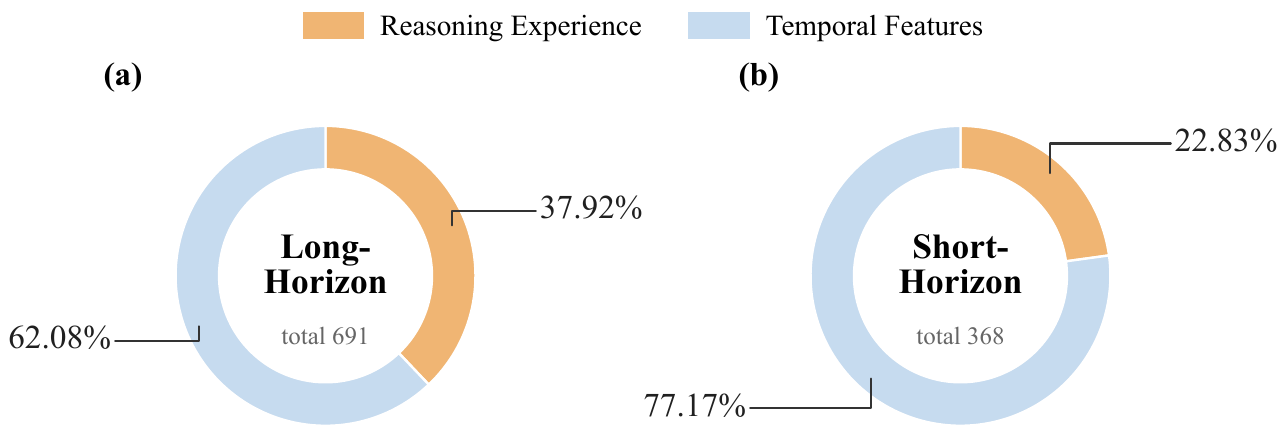}
    \caption{Evidence source preferences across long- and short-term forecasting tasks.}
    \label{fig:evidence_preference}
\end{figure}

As shown in Figure~\ref{fig:evidence_preference}, temporal features dominate acquisitions in both long-term (62.08\%) and short-term (77.17\%) tasks. Long-term forecasting exhibits a greater preference for reasoning experiences, potentially because complex temporal evolution requires complementary guidance from historical experiences. In contrast, short-term forecasting relies more on temporal features to capture immediate dynamics. Although these differences may also reflect dataset characteristics and evidence availability, the observed patterns highlight AdaCast's ability to adapt evidence utilization.

\subsubsection{Reasoning Depth Analysis}
\begin{figure}
    \centering
    \includegraphics[width=1\linewidth]{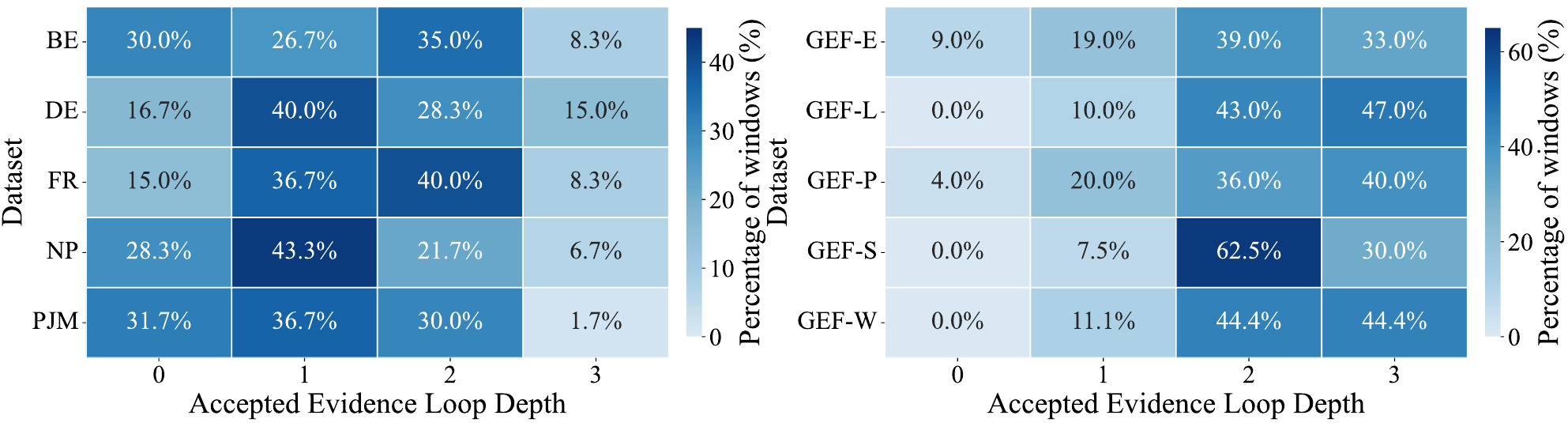}
    \caption{Distribution of accepted evidence loop depths across forecasting tasks.}
    \label{fig:reasoning_depth}
\end{figure}

As shown in Figure~\ref{fig:reasoning_depth}, reasoning depth varies across forecasting tasks. Short-term tasks tend to terminate after fewer evidence acquisition steps, whereas long-term tasks generally involve deeper reasoning, potentially reflecting greater uncertainty in extended temporal evolution. Moreover, diverse reasoning depths within each dataset reveal instance-level variation in evidence requirements. These observations support adaptive stopping, enabling AdaCast to allocate reasoning effort according to the evolving evidence needs of each instance.

\subsection{Reasoning Efficiency Analysis}

Table~\ref{tab:token-consumption} compares AdaCast with a variant that disables sufficiency-based early stopping under identical reasoning backbones, inference settings, and evaluation samples. Without adaptive stopping, reasoning continues until the maximum depth or evidence exhaustion. AdaCast consistently reduces token consumption and inference time across all four datasets, achieving an overall reduction of approximately 45\%. These results demonstrate that adaptive sufficiency effectively reduces computational overhead while preserving instance-specific reasoning.


\subsection{Case Study Analysis}

\begin{figure}[t]
    \centering
    \includegraphics[width=1\linewidth]{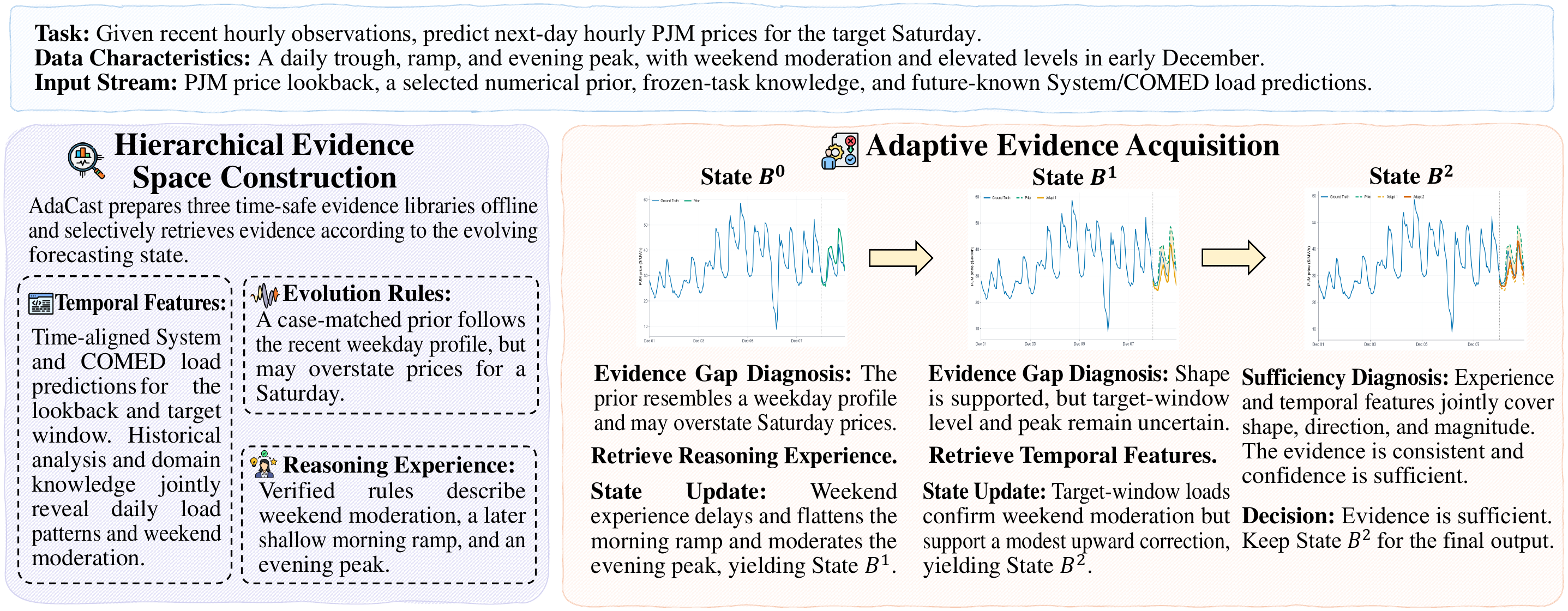}
    \caption{Case study of AdaCast for hierarchical evidence space construction and adaptive evidence reasoning.}
    \label{fig:case_study}
\end{figure}

As shown in Figure~\ref{fig:case_study}, the numerical prior for PJM captures weekly patterns but potentially overestimates Saturday prices. AdaCast first retrieves reasoning experiences to adjust the morning ramp and evening peak, then acquires temporal features to resolve uncertainty in price levels and peak magnitude. Reasoning terminates upon evidence sufficiency. This case illustrates how AdaCast integrates complementary evidence according to the evolving forecasting state, enabling interpretable instance-specific reasoning.

\section{Related Work}

\subsection{Conventional Time Series Forecasting}

Conventional TSF has progressed from statistical assumptions to learned temporal representations. Statistical methods characterize trend, seasonality, and stochastic dependencies~\cite{box2015time,hyndman2008automatic,winters1960forecasting}. Classical machine learning learns nonlinear mappings from handcrafted temporal features~\cite{drucker1996support,chen2016xgboost,masini2023machine}, while deep models capture sequential dependencies with RNNs~\cite{salinas2020deepar}, local patterns with CNNs~\cite{wu2023timesnet,wang2026fact}, spatial-temporal interactions with GNNs~\cite{li2018dcrnn_traffic,jin2024survey}, and long-range or multivariate dependencies with Transformers~\cite{Yuqietal-2023-PatchTST,liuitransformer,wang2026self}. Foundation models, including Chronos~\cite{ansari2024chronos}, TimesFM~\cite{das2024decoder}, MOIRAI~\cite{woo2024unified}, and Sundial~\cite{liu2025sundial}, learn reusable temporal knowledge from diverse pretraining corpora, enabling zero-shot or few-shot transfer across datasets. Despite these advances, forecasting remains primarily grounded in observations and structured covariates~\cite{williams2024context,wang2024timexer}.

\subsection{LLM-Driven Time Series Forecasting}

LLM-driven TSF extends conventional numerical modeling by incorporating semantic understanding, reasoning, and interaction~\cite{chuang2025ltsm,chang2025survey}. Multimodal approaches integrate time series with contextual information, such as  weather, events, and domain knowledge, to enhance forecasting~\cite{siru2025time,jiang2025timexl,liu2025timecma}. Beyond multimodal integration, slow-thinking methods employ multi-step reasoning to capture temporal dynamics, interpret contextual effects, and reconcile conflicting signals~\cite{cheng2025can,luo2025time,chow2024towards}. Agentic systems further extend these capabilities through retrieval, tool use, reflection, and adaptive decision-making within iterative forecasting workflows~\cite{wu2026timeart,zhao2025timeseriesscientist,cheng2026position}. Despite these advances, limited attention has been paid to determining which evidence is useful for individual forecasting instances.

\begin{table}[t]
  \centering
  \caption{Token and time consumption with and without adaptive sufficiency. M denotes millions of tokens.}
  \label{tab:token-consumption}

  \resizebox{\columnwidth}{!}{%
  \begin{tabular}{@{}l|cccccccccc@{}}
    \toprule
    \multirow{2}{*}{Variants}
    & \multicolumn{2}{c}{BE}
    & \multicolumn{2}{c}{PJM}
    & \multicolumn{2}{c}{GEF-S}
    & \multicolumn{2}{c}{GEF-W}
    & \multicolumn{2}{c}{Total} \\
    \cmidrule(lr){2-3}
    \cmidrule(lr){4-5}
    \cmidrule(lr){6-7}
    \cmidrule(lr){8-9}
    \cmidrule(lr){10-11}
      & Tokens & Time & Tokens & Time & Tokens & Time & Tokens & Time & Tokens & Time \\
    \midrule

    w/o Adaptive Sufficiency
      & 11.50M & 11.74 h & 11.60M & 11.19 h & 13.43M & 8.25 h & 12.50M & 7.67 h & 49.03M & 38.85 h \\

    \textbf{AdaCast}
      & \textbf{5.26M} & \textbf{5.89 h} & \textbf{4.67M} & \textbf{5.10 h} & \textbf{9.43M} & \textbf{6.08 h} & \textbf{7.46M} & \textbf{4.73 h} & \textbf{26.81M} & \textbf{21.80 h} \\

    \bottomrule
  \end{tabular}%
  }
\end{table}

\subsection{Heterogeneity in Time Series Forecasting}

Heterogeneity in TSF is commonly studied across scenarios, domains, variables, temporal regimes, and evolving distributions~\cite{shao2024exploring,han2024capacity,liu2023adaptive}. Domain adaptation, transfer learning, regime-aware models, mixture-of-experts, and dynamic adaptation improve robustness to these differences~\cite{wangtowards,shitime}. Such methods primarily adapt models to changes in data sources, distributions, or temporal dynamics. We instead examine instance-level predictive heterogeneity in evidence utility. Even within the same domain, different forecasting instances may benefit from different evidence compositions. A numerical prior may suffice for some instances, whereas others benefit from context that can be redundant elsewhere. AdaCast therefore adapts evidence utilization to individual forecasting instances, complementing model adaptation to heterogeneous data conditions.

\section{Conclusion}

We revisit context-aware TSF from the perspective of instance-level predictive heterogeneity, recognizing that different instances within the same domain may require distinct predictive evidence. To address this challenge, we propose AdaCast, which organizes temporal features, evolution rules, and reasoning experiences into hierarchical evidence and selectively integrates them through state-evolving reasoning. Extensive experiments demonstrate the effectiveness of AdaCast, while further analyses reveal the instance-specific nature of evidence utilization and the efficiency of adaptive reasoning. These findings favor instance-specific evidence reasoning over simply adding more information: one forecast, one world.

\section*{Acknowledgments}

This work was supported by the National Natural Science Foundation of China (Grant Nos. 62525606, 62502486, and U25B2072) and the Fundamental Research Funds for the Central Universities. We also gratefully acknowledge Daoyu Wang and Shuo Yu for their valuable assistance with this work.

\section*{Ethical Considerations}

This work uses publicly available forecasting datasets and involves neither human participants nor personally identifiable information. However, LLM-based reasoning may introduce hallucinations, inconsistent outputs, and additional computational overhead. To address these concerns, AdaCast restricts evidence to information available at the forecasting origin, preserves evidence and reasoning traces for inspection, and employs adaptive stopping to reduce unnecessary computation. Nevertheless, these mechanisms cannot eliminate all potential risks. AdaCast is intended to support decision-making rather than replace expert judgment.

\bibliographystyle{ACM-Reference-Format}
\bibliography{references}

\end{document}